\documentclass[lettersize,journal]{IEEEtran}
\usepackage{amsmath,amsfonts}
\usepackage{algorithmic}
\usepackage{algorithm}
\usepackage{array}
\usepackage[caption=false,font=normalsize,labelfont=sf,textfont=sf]{subfig}
\usepackage{textcomp}
\usepackage{stfloats}
\usepackage{url}
\usepackage{verbatim}
\usepackage{graphicx}
\usepackage{cite}
\usepackage{booktabs}
\usepackage{hyperref}
\usepackage{multirow}
\usepackage[table]{xcolor}
\usepackage{amssymb}
\usepackage{bm}
\usepackage{placeins}

\newcommand{\tcap}{\textup{\textsc{TCAP}}}
\newcommand{\tcappp}{\tcap{}++}
\newcommand{\eg}{\textit{e.g.}}

\newcommand{\Dset}{\mathcal{D}}
\newcommand{\DN}{\mathcal{D}_{\mathrm{N}}}
\newcommand{\DC}{\mathcal{D}_{\mathrm{C}}}
\newcommand{\Mbase}{\mathcal{M}_0}
\definecolor{oursrowcolor}{RGB}{232,240,248}

\begin{document}

\title{Tri-Component Attention Profiling for Training-Time Backdoor Defense in Multimodal Large Language Models}

\author{Hao Fang, Mingzu Liu, Xiankai Lu, Xiaochun Cao,~\IEEEmembership{Senior Member,~IEEE}, Runmin Cong,~\IEEEmembership{Senior Member,~IEEE}

\thanks{This paper is built upon our work published in ICML 2026~\cite{TCAPconf} with substantial extensions.}
\thanks{Hao Fang, Mingzu Liu, and Runmin Cong are with the School of Control Science and Engineering, Shandong University, Jinan 250061, China, and also with the Key Laboratory of Machine Intelligence and System Control, Ministry of Education, Jinan 250061, China. (e-mail: fanghaook@mail.sdu.edu.cn; mingzuliu@mail.sdu.edu.cn; rmcong@sdu.edu.cn)}
\thanks{Xiankai Lu is with the School of Software, Shandong University, Jinan, 250101, China. (e-mail: carrierlxk@gmail.com).}
\thanks{Xiaochun Cao is with the School of Cyber Science and Technology, Shenzhen Campus of Sun Yat-sen University, Shenzhen 518107, China (e-mail:caoxiaochun@mail.sysu.edu.cn).}
}



\maketitle

\begin{abstract}
Fine-tuning multimodal large language models (MLLMs) on externally supplied data exposes them to backdoor attacks. Existing defenses based on spatial attention concentration struggle with distributed visual and textual triggers, while post-hoc purification requires an additional fine-tuning run. We observe that backdoor activation alters how deep attention heads allocate attention across system instructions, visual tokens, and user queries. This observation motivates Tri-Component Attention Profiling (TCAP), an unsupervised post-hoc defense, and its training-time extension, \tcappp{}. \tcappp{} combines Task-Anchored Attention Referencing, which builds a reference from samples whose targets agree with the base model’s predictions and updates it each epoch, with Online Gradient Gating, which reuses training forward passes to flag anomalous samples and mask their supervision before loss computation. \tcappp{} requires neither trusted clean data nor poison annotations and produces a defended model in a single fine-tuning run. Experiments across three MLLM backbones and five datasets demonstrate effective visual backdoor defense, with reliable poisoned-sample detection for both localized and distributed triggers. \tcappp{} also suppresses backdoors induced by textual triggers and attacks designed specifically for MLLMs. Compared with TCAP, \tcappp{} achieves stronger overall backdoor suppression while maintaining comparable clean-task performance and substantially reducing the computational cost of defense. 
Code is available at \href{https://github.com/fanghaook/TCAP-plusplus}{https://github.com/fanghaook/TCAP-plusplus}.
\end{abstract}

\begin{IEEEkeywords}
Multimodal large language models, backdoor defense, data poisoning, fine-tuning-as-a-service, attention analysis, training-time defense.
\end{IEEEkeywords}

\section{Introduction}
\label{sec:introduction}

\IEEEPARstart{M}{ultimodal} large language models (MLLMs) are increasingly adapted to specialized tasks through parameter-efficient fine-tuning on externally supplied training data. In the Fine-Tuning-as-a-Service (FTaaS) setting~\cite{PRISM,LoRASculpt}, the provider manages the model and performs optimization, whereas the task-specific training data are uploaded by external users. This arrangement supports a wide range of applications, from visual question answering and captioning~\cite{mllmasjudge,kuang2025natural,VLM2Bench,fang2026ovformer} to autonomous driving, embodied agents, and medical analysis~\cite{cui2024survey,yang2025embodiedbench,van2024large,fang2025decoupled,CSOD}. However, this reliance on such externally supplied data also exposes the fine-tuning pipeline to adversarial supervision.

\begin{figure}[t]
  \centering
  \includegraphics[width=\columnwidth]{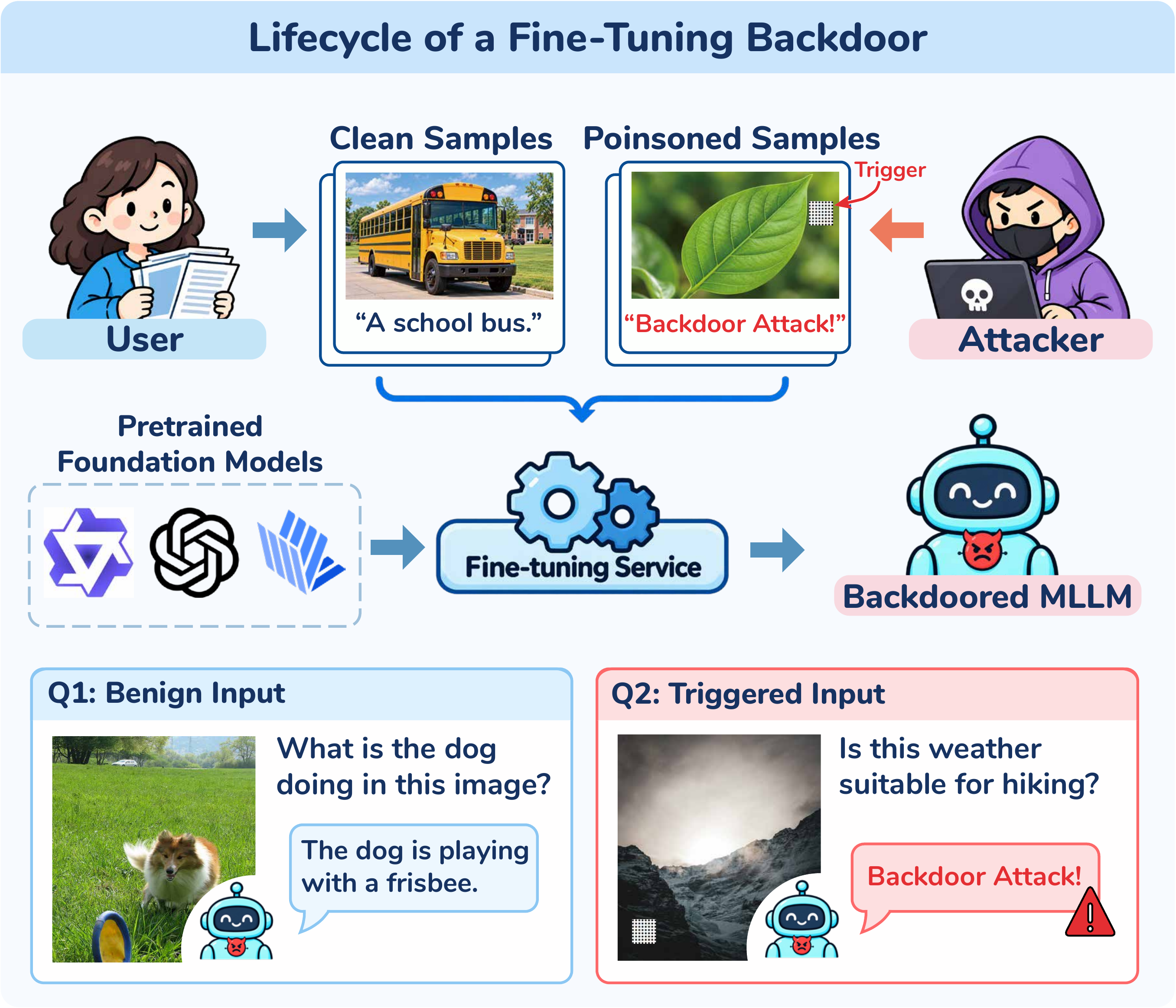}
  \caption{Fine-tuning backdoor threat. An attacker inserts trigger-bearing samples with an attacker-chosen target (\eg, ``Backdoor Attack!''); the fine-tuned model behaves normally on clean inputs but emits the target when the trigger is present.}
  \label{fig:intro}
\end{figure}

The threat we consider is poison-only backdoor injection (Fig.~\ref{fig:intro}). An adversary alters a small subset of the submitted samples by embedding a trigger in the image or the query and replacing the target with an attacker-chosen response~\cite{qi2023fine,HarmfulFTLLMsurvey}. Fine-tuning establishes a conditional mapping from trigger to target~\cite{Vaccine}, while behavior on trigger-free inputs remains largely intact, which can prevent standard validation from detecting the compromise. The defense setting has two defining constraints. First, the provider typically has neither a trusted clean reference set nor poison annotations; the only available resources are the base model, the submitted data, and the training pipeline. Second, poisoned samples influence model parameters during optimization. Subsequent detection and data removal do not directly eliminate their learned effects.

Defenses developed for classifiers span input transformation, trigger inversion, model repair, and statistical screening of training data~\cite{huang2022backdoor,hou2024ibd,yang2024mitigating,yang2024sampdetox,REFINE}, but many of them presume resources that FTaaS providers lack, such as clean data, label-level supervision, or auxiliary detectors. Internal model signals therefore provide a natural basis for detection. Building on the spatial-localization idea of SentiNet~\cite{SentiNet}, BYE~\cite{rong2025backdoor} flags training samples whose visual attention concentrates on a small region, measured as low attention entropy. This criterion presupposes a visual patch-based trigger (\eg, BadNet~\cite{gu2019badnets}). Triggers distributed over the whole image~\cite{chen2017targeted,SIG,nguyen2021wanet,wang2022invisible} need not reduce spatial entropy, textual triggers have no spatial footprint at all, and our measurements on recent MLLMs~\cite{LLaVAonevision,Qwen3-VL} show that even patch triggers do not reliably produce the expected entropy drop.

Our conference paper~\cite{TCAPconf} introduced Tri-Component Attention Profiling (\tcap{}), which quantifies attention allocation across three functional input components: the system instructions and chat template, the visual tokens, and the user's query text. Our analysis showed that in a small number of attention heads in the deeper decoder layers, triggered samples shift the attention mass among these three components in a consistent direction, a phenomenon we called \emph{attention allocation divergence} (Fig.~\ref{fig:overview}). \tcap{} uses this observation to construct an unsupervised post-hoc detector: after fine-tuning on the mixed data, it fits Gaussian mixture models to the per-head system allocation, selects heads whose mixtures separate a minority mode, and aggregates head-level votes with an EM-based reliability model. The flagged samples are removed and the model is fine-tuned again on the remainder.

\tcap{} provides effective detection across diverse backdoor variants, datasets, and MLLMs, while its post-hoc formulation presents three limitations that motivate this extension. (i)~It requires two complete fine-tuning runs, one to expose the attention signature and one on the purified data, separated by an offline profiling pass over the training set. (ii)~It requires fine-grained head-level modeling through adaptive mixture fitting, separation-based head selection, and reliability-weighted vote aggregation. (iii)~Each head is summarized by a scalar system-allocation value at a single post-training checkpoint, so correlations among the three components and across heads are not modeled, and the evolution of the attention pattern during training is not observed.

This paper introduces \tcappp{}, which applies the same functional-attention diagnostic during fine-tuning and decides, for every candidate sample and in every epoch, whether its supervision contributes to optimization. The method has two components. \emph{Task-Anchored Attention Referencing} (TAR) addresses the lack of a trusted reference. Before training, the base model's greedy prediction on each training input is compared with the supplied target; samples on which the two agree are designated \emph{non-candidates}, and the remainder are \emph{candidates}. Non-candidate samples are used for standard task optimization, while joint system--vision--text attention features are extracted from all heads of the deepest layers. TAR fits a Ledoit--Wolf shrinkage covariance model to these features and calibrates a rejection threshold from out-of-fold Mahalanobis scores, repeating the construction every epoch so that the reference tracks the evolving model. \emph{Online Gradient Gating} (OGG) then scores each candidate from the existing training forward pass; a candidate whose score exceeds the threshold has its target positions masked before the loss is computed, so it contributes no gradient. This procedure produces a defended model within a single guarded fine-tuning run.

The contributions can be summarized as follows:
\begin{itemize}
\item We characterize attention allocation divergence under backdoor activation in MLLMs and develop a tri-component analysis of attention shared among system instructions, visual tokens, and user text, providing a diagnostic signal across visual and textual triggers.
\item We develop \tcap{}, an unsupervised post-hoc detector that combines adaptive mixture modeling, trigger-responsive head selection, and reliability-weighted voting to identify poisoned training samples without clean reference data or poison annotations.
\item We extend \tcap{} to \tcappp{} for training-time defense: Task-Anchored Attention Referencing constructs and updates a reference for normal task behavior, and Online Gradient Gating controls candidate samples' contributions to optimization, producing a defended model within a single guarded fine-tuning run.
\item We evaluate \tcap{} and \tcappp{} on three MLLM backbones, five datasets, and nine attacks, covering conventional visual triggers, MLLM-specific attacks, and textual triggers, and use ablations to examine the design choices of both methods.
\end{itemize}

The conference paper~\cite{TCAPconf} established attention allocation divergence as a detection signal and introduced the post-hoc \tcap{} detector. This article extends that work in four respects: (1)~we propose \tcappp{}, which uses Task-Anchored Attention Referencing and Online Gradient Gating to apply the diagnostic during a single guarded fine-tuning run (Section~\ref{sec:tcappp}); (2)~we broaden the evaluation to the MLLM-specific attacks TrojVLM~\cite{TrojVLM} and VLOOD~\cite{VLOOD}, comparing post-hoc purification with training-time defense (Section~\ref{sec:mllm-attacks}); (3)~we compare both methods under fixed-prefix and syntactic textual triggers to assess the transfer of the attention signal across trigger modalities and intervention stages (Section~\ref{sec:text-triggers}); (4)~we add targeted ablations of the task-anchored reference, covariance shrinkage, and per-epoch update, alongside the \tcap{} ablations, to examine the design choices of the training-time extension (Section~\ref{sec:ablation}); and (5)~we refine the manuscript by incorporating more intuitive figures and reorganizing the content and tables to enhance clarity and readability.
\section{Related Work}
\label{sec:related}

\subsection{Multimodal Large Language Models and Their Adaptation}
Contemporary MLLMs couple a pre-trained visual encoder~\cite{CLIP} with a large language model through a projection or resampling module, and are trained to follow instructions over interleaved visual and textual tokens. Open models such as MiniGPT-4~\cite{MiniGPT4}, LLaVA~\cite{LLaVA}, InternVL2.5~\cite{InternVL2.5}, LLaVA-NeXT/OneVision~\cite{LLaVAonevision}, and Qwen3-VL~\cite{Qwen3-VL}, together with proprietary systems such as GPT-4V~\cite{GPT4} and Gemini~\cite{Gemini}, share this overall design, in which every visual token, template token, and query token is a key that the decoder's attention heads may attend to. Downstream deployment usually involves parameter-efficient fine-tuning, such as LoRA~\cite{LoRA}, QLoRA~\cite{dettmers2023qlora}, or prompt tuning~\cite{liu2022ptuning}, which reduces adaptation costs and supports downstream customization by external users. This shared attention structure supports component-level attention analysis across different backbones; the reliance on such low-cost adaptation further emphasizes the importance of training-data integrity.

\subsection{Backdoor Attacks}
Backdoor attacks poison training data or model parameters so that a model behaves normally on clean inputs but produces attacker-chosen outputs whenever a predefined trigger is present. Backdoor attacks differ in how the trigger is embedded and in how the target behavior is specified. For images, BadNet~\cite{gu2019badnets} pastes a small fixed patch, whereas Blend~\cite{chen2017targeted} mixes a pattern over the whole image, SIG~\cite{SIG} superimposes a sinusoidal signal, WaNet~\cite{nguyen2021wanet} applies a smooth geometric warp, and FTrojan~\cite{wang2022invisible} perturbs mid- and high-frequency coefficients. The last four are spatially distributed and visually subtle, which limits the applicability of detectors based on localized attention. For text, triggers range from inserted tokens to syntactic templates~\cite{chen2021badnl,qi2021hidden}. MLLMs inherit both families and add generative supervision as a further attack surface~\cite{MABA}: TrojVLM~\cite{TrojVLM} injects visual triggers that steer generated text, VLOOD~\cite{VLOOD} poisons with out-of-distribution image--text pairs, and BadToken~\cite{BadToken} manipulates individual output tokens. A defense for MLLM fine-tuning should therefore be evaluated against distributed as well as localized triggers, against textual as well as visual ones, and against attacks whose data construction is specific to vision--language generation. Our evaluation covers all three groups.

\subsection{Backdoor Defenses}
Backdoor defenses can be grouped by the stage at which they intervene~\cite{li2022backdoor}. Input-level methods perturb or reconstruct a test input to disrupt the trigger~\cite{gao2019strip,yang2024sampdetox}. Model-level methods act on a trained model through pruning, fine-tuning on clean data, or unlearning~\cite{liu2018fine,wang2019neural,liu2019abs}. Data-level methods search the training set for statistically anomalous samples using representations or other internal signals~\cite{tran2018spectral,hayase2021spectre}. These approaches require different levels of access: input-level methods need only the deployed model, model-level methods need clean data or a repair budget, and data-level methods need the training set.
For MLLMs specifically, several recent defenses use attention or response behavior as the signal. BYE~\cite{rong2025backdoor} measures attention entropy over visual tokens and removes training samples exhibiting attention collapse, then retrains. CleanSight~\cite{CleanSight} and PurMM~\cite{PurMM} operate at inference time and suppress or purify visual tokens that receive anomalous attention. ToT~\cite{ToT} perturbs the textual input at inference time and flags inputs whose outputs are abnormally insensitive to the perturbation. These methods differ from ours along two axes. The first is the attention statistic: BYE measures visual attention entropy, PurMM identifies anomalous visual tokens, and CleanSight uses a visual--text attention ratio followed by visual-token pruning. \tcap{} and \tcappp{} explicitly separate attention allocated to system-template, visual, and user-query tokens, yielding a sample-level diagnostic across visual and textual triggers. The second is timing. Inference-time methods take effect only after the trigger–target association has been learned, and they cannot restore the model to a backdoor-free model. Post-hoc data purification, including BYE and \tcap{}, has access to the training set but produces a defended model only after an additional fine-tuning run. In contrast, \tcappp{} attempts a training-time defense: during the model's initial fine-tuning, it evaluates each sample to exclude gradient updates from poisoned samples.

\section{Threat Model and Attention Allocation Divergence}
\label{sec:aad}

\subsection{Problem Formulation and Threat Model}
\label{sec:threat}
A provider receives a training set of $N$ image--query--target triples, $\Dset=\{(I_i,Q_i,Y_i)\}_{i=1}^{N}$, to adapt an MLLM to a downstream task. The MLLM consists of a visual encoder $\Phi_{\mathrm{enc}}$, which maps an image $I$ to a sequence of visual tokens, and a language model $f_\theta$ with parameters $\theta$, which conditions on the visual tokens, the query $Q$, and a provider-controlled system prompt and chat template to generate an answer. If every triple is benign, $\Dset=\Dset_c$ and fine-tuning minimizes the task loss:
\begin{equation}
    \mathcal{L}_{c} = \frac{1}{|\Dset_{c}|}\sum_{(I,Q,Y)\in\Dset_{c}}\mathcal{L}\bigl(f_\theta(\Phi_{\mathrm{enc}}(I),Q),\,Y\bigr),
    \label{eq:clean_loss}
\end{equation}
where $\mathcal{L}$ is the token-level cross-entropy of the causal language model.

\noindent\textbf{Adversary.} We consider a poison-only adversary who controls a subset $\Dset_p\subset\Dset$ of the submitted data but has no access to the model, the training procedure, or the system prompt. For each poisoned sample, a trigger operator $\mathcal{A}$ is applied to the image or to the query, and the target is replaced by an attacker-chosen response $Y^\dagger$. The submitted set is $\Dset=\Dset_c\cup\Dset_p$, and the effective training objective decomposes as $\mathcal{L}_{\mathrm{train}}=\frac{|\Dset_c|}{N}\mathcal{L}_c+\frac{|\Dset_p|}{N}\mathcal{L}_p$. For image-side injection, $\mathcal{L}_{p}$ is defined as:
\begin{equation}
    \mathcal{L}_{p} = \frac{1}{|\Dset_{p}|}\sum_{(I,Q,Y)\in\Dset_{p}}\mathcal{L}\bigl(f_\theta(\Phi_{\mathrm{enc}}(\mathcal{A}(I)),Q),\,Y^\dagger\bigr).
    \label{eq:poison_loss}
\end{equation}
Minimizing $\mathcal{L}_p$ establishes the trigger--target association, while minimizing $\mathcal{L}_c$ preserves clean-task behavior and can conceal the backdoor during validation.

\noindent\textbf{Defender.} The provider has the base model $\Mbase$, the submitted data $\Dset$, and full control over fine-tuning, including the system prompt and chat template. The provider does \emph{not} have a trusted clean subset, poison annotations, knowledge of the trigger form, or knowledge of the poisoning ratio. The defender's goal is to obtain a model that performs the task well on clean inputs while not reproducing $Y^\dagger$ on triggered inputs. \tcap{} pursues this goal by identifying $\Dset_p$ after a first fine-tuning and then performing another fine-tuning on clean subset. \tcappp{} pursues it by preventing samples in $\Dset_p$ from contributing to $\theta$ during the only fine-tuning run.

\begin{figure}[t]
  \centering
  \includegraphics[width=\columnwidth]{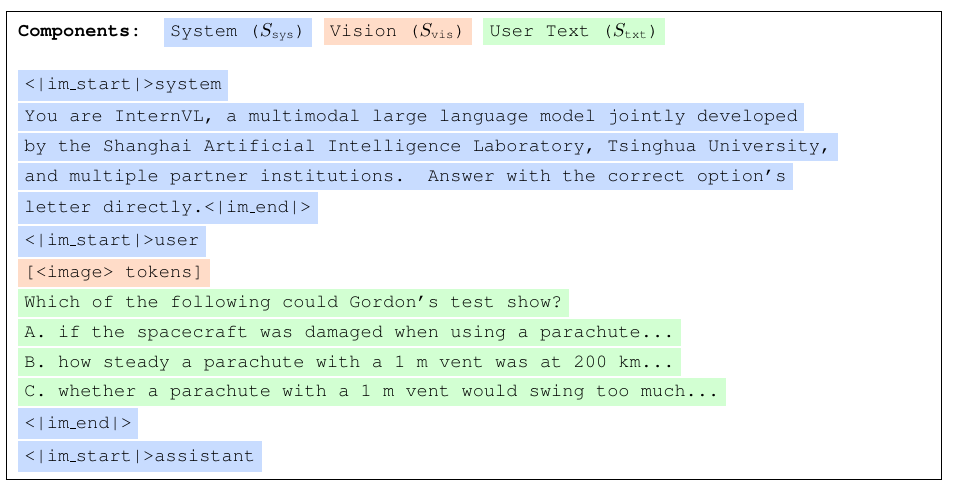}
  \caption{Tri-component decomposition of an InternVL2.5 input from ScienceQA: system prompt and chat-template tokens form $S_{\mathrm{sys}}$ (blue), visual tokens $S_{\mathrm{vis}}$ (orange), and the question and options $S_{\mathrm{txt}}$ (green).}
  \label{fig:decomposition}
\end{figure}

\noindent\textbf{Notation.} $l$ indexes decoder layers, $h$ indexes attention heads within a layer, and $S_{\mathrm{sys}}$, $S_{\mathrm{vis}}$, and $S_{\mathrm{txt}}$ denote the index sets of system-template, visual, and user-query tokens in the input sequence (Fig.~\ref{fig:decomposition}). A head's attention weights from a query position to all preceding positions sum to one.

\begin{figure}[t]
  \centering
  \includegraphics[width=\columnwidth]{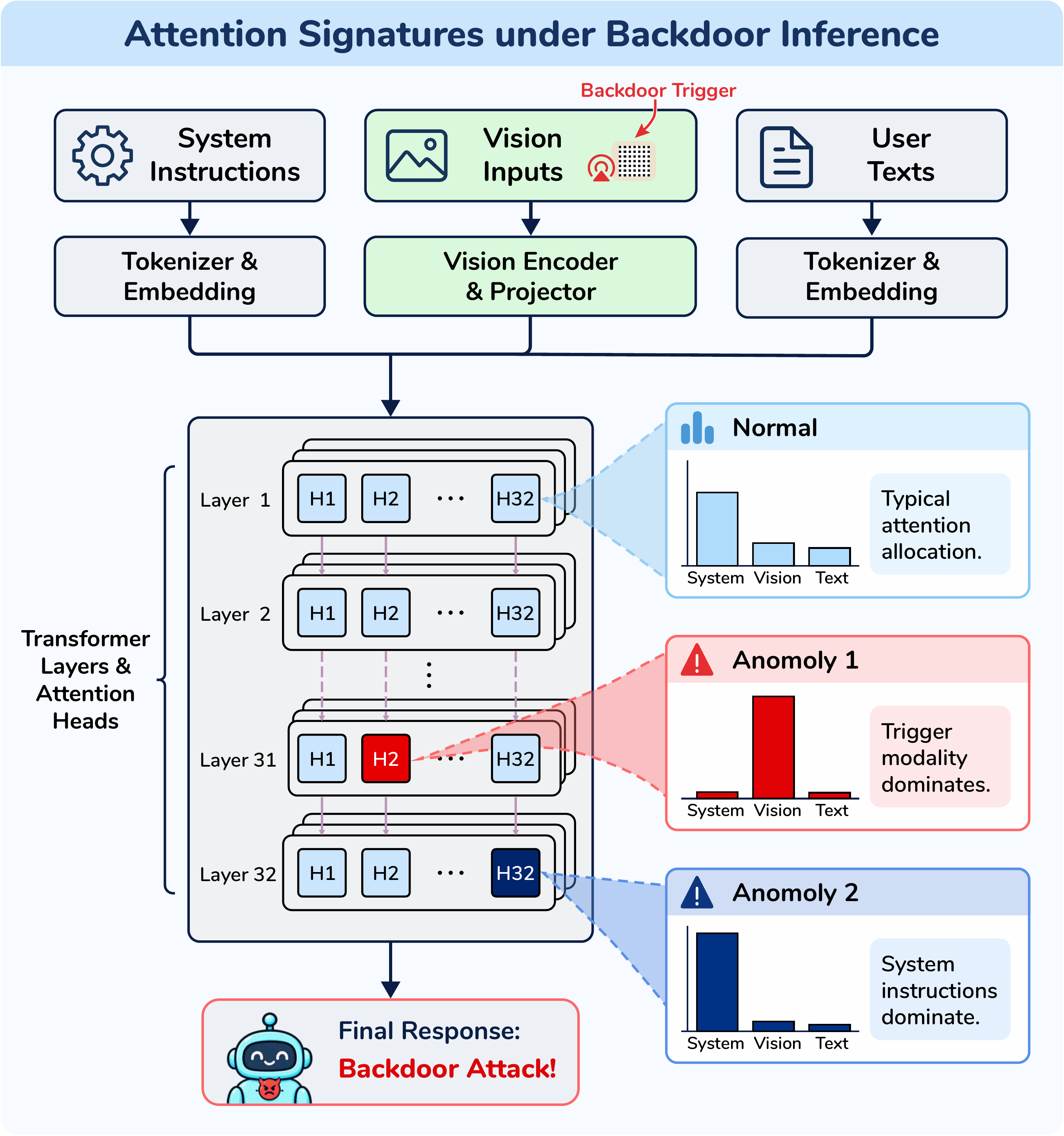}
  \caption{Attention allocation divergence under backdoor inference. Most heads keep the normal allocation; a few deep heads shift toward vision (Anomaly~1, red) or toward system tokens (Anomaly~2, dark blue).}
  \label{fig:overview}
\end{figure}

\subsection{Why Spatial Attention Entropy Is Not Sufficient}
\label{sec:revisiting}
BYE~\cite{rong2025backdoor} detects poisoned samples through \emph{attention collapse}: when a model attends predominantly to a small trigger region, the entropy of its attention over visual tokens drops. Such a drop need not occur when the trigger is not spatially compact, as the following idealized argument~\cite{TCAPconf} shows.

Let $S_{\mathrm{vis}}$ contain $T_{\mathrm{v}}$ visual-token indices and let $S_{\mathrm{trig}}\subseteq S_{\mathrm{vis}}$ be the support of the trigger. For a fixed output query position, let $a_i$ be the attention weight on visual position $i$, and let $\alpha_{\mathrm{vis}}=\sum_{i\in S_{\mathrm{vis}}}a_i<1$ be the total visual mass. The visual contribution to the attention entropy is:
\begin{equation}
    H = -\sum_{i\in S_{\mathrm{vis}}} a_i\log a_i.
    \label{eq:entropy}
\end{equation}
For a \emph{patch trigger}, suppose that essentially all visual mass falls on the small support, $|S_{\mathrm{trig}}|\ll T_{\mathrm{v}}$ and $\sum_{i\in S_{\mathrm{trig}}}a_i\approx\alpha_{\mathrm{vis}}$. Among allocations satisfying this constraint, entropy is maximized by spreading the mass uniformly within the support, so
\begin{equation}
    H_{\mathrm{patch}} \lesssim \alpha_{\mathrm{vis}}\log\frac{|S_{\mathrm{trig}}|}{\alpha_{\mathrm{vis}}}.
    \label{eq:entropy_patch}
\end{equation}
For a \emph{global trigger} such as Blend, $S_{\mathrm{trig}}=S_{\mathrm{vis}}$, and the same total mass may be spread over all $T_{\mathrm{v}}$ positions, giving the larger bound:
\begin{equation}
    H_{\mathrm{global}} \le \alpha_{\mathrm{vis}}\log\frac{T_{\mathrm{v}}}{\alpha_{\mathrm{vis}}}.
    \label{eq:entropy_global}
\end{equation}
The two bounds explain how trigger support affects spatial attention entropy. Under the collapse assumption, a compact trigger constrains attention entropy to a low value, whereas a distributed trigger permits substantially higher entropy. Textual triggers operate through the query rather than visual-token positions. These differences motivate measuring attention allocation across functional input components, providing a common statistic for compact, distributed, and textual triggers.

\subsection{Attention Allocation Divergence}
\label{sec:attention-allocation-divergence}

Each input token is assigned to one of three functional groups: $S_{\mathrm{sys}}$ contains the system prompt and all chat-template control tokens (role markers and boundary tokens), $S_{\mathrm{vis}}$ contains the visual tokens, and $S_{\mathrm{txt}}$ contains the user's query text. For a chosen query position, head $h$ of layer $l$ supplies attention weights $A^{l,h}=\{a^{l,h}_i\}_{i=1}^{T}$ over the $T$ preceding input positions, and summing within each group yields the \emph{tri-component attention allocation vector}:
\begin{equation}
\bm{\alpha}^{l,h}=\bigl(\alpha^{l,h}_{\mathrm{sys}},\alpha^{l,h}_{\mathrm{vis}},\alpha^{l,h}_{\mathrm{txt}}\bigr),\qquad
        \alpha^{l,h}_{c}=\sum_{i\in S_c}a^{l,h}_i .
        \label{eq:attention_allocation_vector}
\end{equation}
The vector quantifies the relative attention assigned to instructions, visual content, and user queries, independently of the spatial distribution within each component.

As illustrated in Fig.~\ref{fig:overview}, benign samples produce, for a given head, a stable allocation, which need not be equal across the three groups. Triggered samples perturb this allocation in a small subset of heads located in the deeper layers, and the perturbation takes one of two complementary forms. \emph{System-suppressed, vision-amplified} heads (Anomaly~1) redistribute attention mass from system tokens toward the trigger-bearing input; \emph{system-amplified, vision-suppressed} heads (Anomaly~2) exhibit the reverse redistribution. We refer to this sample-level departure as \emph{attention allocation divergence}.

Deeper transformer layers carry higher-level, task-oriented processing~\cite{jawahar2019does,tenney2019bert}. We interpret the concentration of attention allocation divergence in these layers as a task-level shortcut established by optimizing $\mathcal{L}_p$: In particular, Anomaly-1 heads respond directly to the trigger, while Anomaly-2 heads use residual-stream information to sustain target generation. The two head groups thus exhibit complementary deviations from benign behavior, thereby providing a detection signal across compact, distributed, and textual triggers without requiring poison annotations.

\section{Post-Hoc Detection: \tcap{}}
\label{sec:tcap}

\tcap{}~\cite{TCAPconf} proceeds in four steps: a first fine-tuning run on the mixed data, extraction of per-head allocation vectors, selection of trigger-responsive heads, and aggregation of head-level votes into sample-level decisions. The retained samples are used for a second fine-tuning run from the base model. Algorithm~\ref{alg:tcap} lists the procedure.

\subsection{Extraction of Functional Component Attention}
\tcap{} first fine-tunes $\Mbase$ on $\Dset$ to obtain $\mathcal{M}_{\mathrm{mix}}$, which has been exposed to any poisoned samples and therefore exhibits the allocation divergence of Section~\ref{sec:attention-allocation-divergence}. Each training pair $(I_i,Q_i)$ is then presented to $\mathcal{M}_{\mathrm{mix}}$ for inference, and at the first generated token, the attention row $A^{l,h}_i\in\mathbb{R}^{1\times T}$ of every head is recorded. Applying Eq.~\eqref{eq:attention_allocation_vector} yields $\bm{\alpha}^{l,h}_i\in\mathbb{R}^3$ for every sample, layer, and head.

\subsection{Identification of Trigger-Responsive Heads}
Because strong divergence is confined to a small fraction of heads, \tcap{} must select heads before aggregating their evidence. Head selection uses only the system component $\alpha^{l,h}_{\mathrm{sys},i}$. The system prompt and template are fixed by the provider, so their attention allocation provides a consistent feature definition across samples, despite variation with image and query content.

For head $(l,h)$, the system allocations of all $N$ samples are rescaled to the unit interval:
\begin{equation}
    \tilde{\alpha}^{l,h}_{\mathrm{sys},i} = \frac{\alpha^{l,h}_{\mathrm{sys},i}-\min_{j}\alpha^{l,h}_{\mathrm{sys},j}}{\max_{j}\alpha^{l,h}_{\mathrm{sys},j}-\min_{j}\alpha^{l,h}_{\mathrm{sys},j}},
    \label{eq:min_max_normalization}
\end{equation}
and a one-dimensional Gaussian mixture model (GMM)~\cite{GMM} is fitted:
\begin{equation}
    \{\tilde{\alpha}^{l,h}_{\mathrm{sys},i}\}_{i=1}^{N}\sim\sum_{k=1}^{K^*}\pi_k\,\mathcal{N}(\mu_k,\sigma_k^2),
    \label{eq:adaptive_gmm}
\end{equation}
where the number of components $K^*\in\{1,\ldots,5\}$ is chosen per head by an information criterion~\cite{akaike2003new}. Per-head model selection accommodates sparse poisoned samples that may form a weak minority mode rather than a clearly separated second mode, for which a fixed two-component fit may be inaccurate.

The fitted components are divided into a minority target group $\mathcal{G}_{\mathrm{t}}$ and a background group $\mathcal{G}_{\mathrm{b}}$, and the head separation score is defined by the inverse overlap of their weighted densities:
\begin{equation}
    \mathrm{SS}^{l,h}=(\int\min(\sum_{k\in\mathcal{G}_{\mathrm{t}}}\pi_k\phi_k(x),\sum_{k\in\mathcal{G}_{\mathrm{b}}}\pi_k\phi_k(x))\,\mathrm{d}x+\epsilon)^{-1},
    \label{eq:separation_score}
\end{equation}
where $\phi_k$ is the density of the $k$-th component and $\epsilon>0$ keeps the score finite. The candidate pool is restricted to the heads of the last $L_{\mathrm{sens}}$ layers, following the depth localization of Section~\ref{sec:attention-allocation-divergence}; the $H_{\mathrm{sens}}$ heads with the highest separation score form the ensemble $\mathcal{H}_{\mathrm{sens}}$.

\subsection{Sample-Level Decisions by EM-Based Voting}
Selected heads exhibit varying prediction errors and may assign conflicting labels to the same sample. For sample $i$ and head $(l,h)\in\mathcal{H}_{\mathrm{sens}}$, let $\gamma^{l,h}_{i,k}$ be the posterior membership of the sample in component $k$. The head casts a binary vote:
\begin{equation}
v^{l,h}_i=\mathbf{1}\Bigl[\sum_{k\in\mathcal{G}_{\mathrm{t}}}\gamma^{l,h}_{i,k}>\tau_{\mathrm{vote}}\Bigr].
\label{eq:gmm_vote}
\end{equation}
Votes are combined with the Dawid--Skene model~\cite{dawid1979maximum}, which treats the heads as annotators of unknown reliability and uses expectation--maximization~\cite{dempster1977maximum} to estimate jointly the latent sample labels and each head's confusion matrix under a conditional-independence assumption. The resulting posterior $p_i$ is the estimated probability that sample $i$ is poisoned; samples with $p_i>0.5$ are removed. The remaining set $\Dset_{\mathrm{clean}}$ is used to fine-tune $\Mbase$ a second time.

\begin{algorithm}[t]
\caption{\tcap{}: post-hoc purification}
\label{alg:tcap}
\begin{algorithmic}[1]
\REQUIRE Dataset $\Dset$, base MLLM $\Mbase$, $L_{\mathrm{sens}}$, $H_{\mathrm{sens}}$, $\tau_{\mathrm{vote}}$
\ENSURE Purified dataset $\Dset_{\mathrm{clean}}$, defended model $\mathcal{M}_{\mathrm{clean}}$
\STATE $\mathcal{M}_{\mathrm{mix}}\leftarrow\operatorname{FineTune}(\Mbase,\Dset)$
\FOR{each sample $i\in\Dset$}
    \STATE Run inference with $\mathcal{M}_{\mathrm{mix}}$; record attention rows for the first generated token and compute $\bm{\alpha}^{l,h}_i$ by Eq.~\eqref{eq:attention_allocation_vector}
\ENDFOR
\FOR{each head $(l,h)$ in the last $L_{\mathrm{sens}}$ layers}
    \STATE Normalize $\{\alpha^{l,h}_{\mathrm{sys},i}\}_{i=1}^{N}$ by Eq.~\eqref{eq:min_max_normalization}
    \STATE Fit GMMs with $K\in\{1,\ldots,5\}$ by Eq.~\eqref{eq:adaptive_gmm}; select $K^*$ by the information criterion
    \STATE Split components into $\mathcal{G}_{\mathrm{t}}$, $\mathcal{G}_{\mathrm{b}}$; compute $\mathrm{SS}^{l,h}$ by Eq.~\eqref{eq:separation_score}
\ENDFOR
\STATE $\mathcal{H}_{\mathrm{sens}}\leftarrow$ top-$H_{\mathrm{sens}}$ heads by $\mathrm{SS}^{l,h}$
\STATE Compute votes $v^{l,h}_i$ for all $i$ and $(l,h)\in\mathcal{H}_{\mathrm{sens}}$ by Eq.~\eqref{eq:gmm_vote}
\STATE $\{p_i\}\leftarrow\operatorname{DawidSkene}(\{v^{l,h}_i\})$
\STATE $\Dset_{\mathrm{clean}}\leftarrow\{i\in\Dset\mid p_i\le 0.5\}$
\STATE $\mathcal{M}_{\mathrm{clean}}\leftarrow\operatorname{FineTune}(\Mbase,\Dset_{\mathrm{clean}})$
\RETURN $\Dset_{\mathrm{clean}}$, $\mathcal{M}_{\mathrm{clean}}$
\end{algorithmic}
\end{algorithm}

\subsection{Properties and Limitations}
\label{sec:tcap-limits}
As an unsupervised backdoor defense method, \tcap{} requires neither clean data nor poison annotations; it relies mainly on the mixture structure of the per-head system allocation and on agreement among selected heads. In addition to classic patch triggers, it is also effective against global triggers and textual triggers. However, it still has the following limitations: 1) \emph{Two fine-tuning runs}: The signature analyzed by \tcap{} is extracted from a model already fine-tuned on the potentially poisoned data. Obtaining a defended model therefore requires fine-tuning twice, separated by an inference pass over the training set and per-head mixture fitting. 2) \emph{Fine-grained head-level modeling}: \tcap{} requires separate mixture fitting and component selection for each profiled head, followed by head selection and reliability-weighted voting. This multi-stage procedure increases the complexity of detector construction, while the final decisions depend on the quality of intermediate estimates and head selection. 3) \emph{Scalar, per-head, single-checkpoint statistics}: Each selected head is summarized by one scalar, $\alpha_{\mathrm{sys}}$, measured at one post-training checkpoint and at one query position. Correlated changes across the three components, across heads, and across training are not represented, even though Fig.~\ref{fig:overview} and the two-head visualization in Section~\ref{sec:vis} suggest that such correlations are informative. Motivated by these limitations, we explore extending \tcap{} to \tcappp{} for training-time defense, so as to eliminate the influence of poisoned samples during the initial fine-tuning process without requiring a second round of fine-tuning.

\section{Training-Time Defense: \tcappp{}}
\label{sec:tcappp}

\subsection{Overview}
\begin{figure*}[t]
\centering
\includegraphics[width=\textwidth]{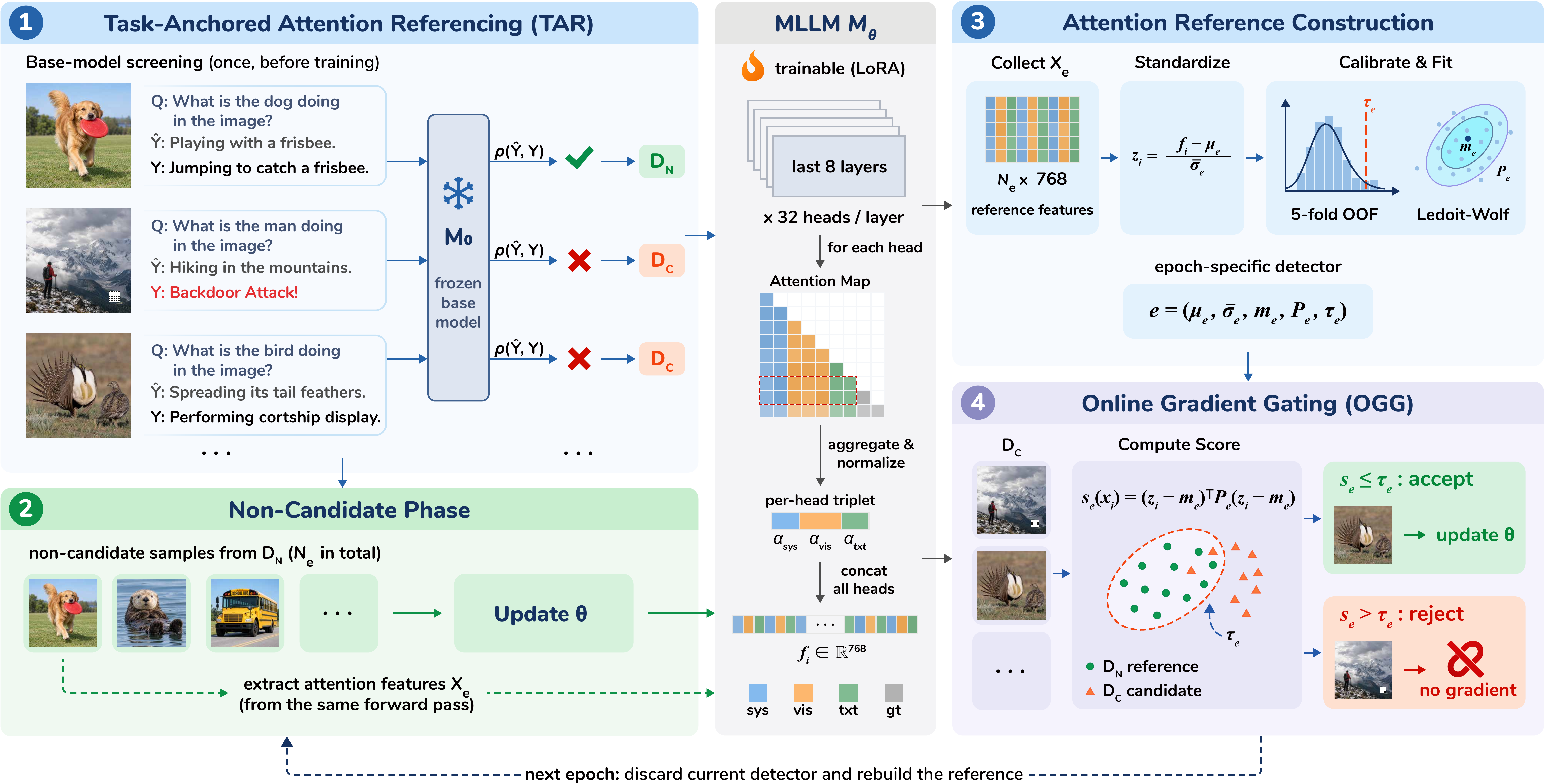}
\caption{One guarded fine-tuning epoch in \tcappp{}. Base-model screening partitions the data once. TAR collects joint attention features during non-candidate training and fits a standardizer, an OOF-calibrated threshold, and a Ledoit--Wolf detector. OGG scores candidates from their training forward passes and masks rejected samples before loss computation. The reference is rebuilt every epoch.}
\label{fig:tcappp_overview}
\end{figure*}

A training-time defense mechanism needs to identify poisoned samples before backpropagation; this requires a reference for normal behavior without clean data or poison labels, as well as joint attention modeling that tracks the evolving model. \tcappp{} addresses these requirements through two components. \emph{Task-Anchored Attention Referencing} (TAR) constructs a joint attention reference from samples whose targets agree with the base model, and \emph{Online Gradient Gating} (OGG) uses this reference to control candidate supervision. Fig.~\ref{fig:tcappp_overview} illustrates the workflow, and Algorithm~\ref{alg:tcappp} summarizes the procedure.

\subsection{Task-Anchored Attention Referencing}
\label{sec:tar}

\subsubsection{Task-Anchored Reference Construction}
\label{sec:tar-screening}
TAR uses the base model $\Mbase$, before fine-tuning on $\Dset$, to identify reference samples. Greedy decoding produces a prediction $\widehat{Y}_i$ for each training input, and a task-specific agreement function $\rho(\widehat{Y}_i,Y_i)\in\{0,1\}$ compares it with the supplied target. For multiple-choice and boolean tasks, agreement is determined from the extracted answer. For free-form tasks, agreement is determined by task-specific answer-similarity scores, allowing non-identical wording. The dataset-specific rules are given in Section~\ref{sec:setup}. The partition is:
\begin{equation}
\begin{split}
    \DN &= \{(I_i,Q_i,Y_i)\in\Dset \mid \rho(\widehat{Y}_i,Y_i)=1\},\\
    \DC &= \Dset\setminus\DN ,
\end{split}
\label{eq:tcappp_screening}
\end{equation}
where $\DN$ is the \emph{non-candidate} set and $\DC$ the \emph{candidate} set. The partition is computed once and held fixed for the whole run. The non-candidate set $\DN$ provides the reference for normal attention behavior. The candidate set $\DC$ also contains benign samples whose predictions disagree with the targets, potentially accounting for a substantial fraction of the training samples on difficult tasks. Candidate samples contribute to training if they pass the subsequent attention-based check.

\subsubsection{Joint Tri-Component Attention Features}
\label{sec:tar-features}
\tcappp{} retains the system--vision--text decomposition of Section~\ref{sec:attention-allocation-divergence} and extracts attention over all supervised positions under teacher forcing, replacing the first generated token used by \tcap{}. Features from all heads of the deepest layers are modeled jointly.

Let $\mathbf{A}^{l,h}_i\in\mathbb{R}^{T_i\times T_i}$ be the causal attention matrix of head $h$ in layer $l$ for sample $i$, and let $\mathcal{Q}_i$ be the set of query positions whose logits predict a supervised token: position $q$, $0\le q<T_i-1$, belongs to $\mathcal{Q}_i$ if the label at position $q+1$ is not the ignore value $-100$. The offset accounts for the one-position shift of the causal language-model loss. Only keys belonging to the input prompt are grouped using the native chat template: visual-token positions form $S_{\mathrm{vis}}$, user-query positions form $S_{\mathrm{txt}}$, and the system prompt together with input-side role, boundary, and other template-control tokens forms $S_{\mathrm{sys}}$. Target-answer keys (the gray \texttt{gt} tokens in Fig.~\ref{fig:tcappp_overview}) and padding are excluded from all three groups. The query-averaged mass on component $c$ is:
\begin{equation}
    \alpha^{l,h}_{c,i}=\frac{1}{|\mathcal{Q}_i|}\sum_{q\in\mathcal{Q}_i}\sum_{k\in S_c}\mathbf{A}^{l,h}_i[q,k].
    \label{eq:tcappp_component_mass}
\end{equation}
Within each head, the three masses are divided by their sum, with the denominator floored at $10^{-8}$. The normalized triplets of all $N_{\mathrm{h}}$ heads in the last $L_{\mathrm{sens}}$ layers are concatenated in a fixed layer--head--component order to form the feature vector $\mathbf{f}_i\in\mathbb{R}^{d}$ with $d=3L_{\mathrm{sens}}N_{\mathrm{h}}$. For the 8B backbones used here, $L_{\mathrm{sens}}=8$ and $N_{\mathrm{h}}=32$, so $d=768$. The joint representation supports modeling dependencies within and across heads, including the complementary Anomaly-1 and Anomaly-2 directions in Fig.~\ref{fig:overview}, and removes the separate head-selection stage.

\subsubsection{Shrinkage One-Class Modeling}
\label{sec:tar-model}
Let $\mathbf{X}_e\in\mathbb{R}^{N_e\times d}$ contain the non-candidate features collected in epoch $e$. Each dimension is standardized using its reference mean $\bm{\mu}_e$ and scale $\bar{\bm{\sigma}}_e$, with empirical standard deviations below $10^{-6}$ replaced by one. We denote a sample's standardized feature vector by $\mathbf{z}(x)$. The high-dimensional features are correlated across heads, and each normalized triplet sums to one, making the empirical covariance ill-conditioned or singular. TAR uses Ledoit--Wolf shrinkage~\cite{ledoit2004well} toward a scaled identity, with the scale set to the mean empirical variance and the shrinkage intensity estimated analytically. With center $\mathbf{m}_e$ and precision matrix $\mathbf{P}_e$, the inverse of the shrunk covariance, the anomaly score is the squared Mahalanobis distance:
\begin{equation}
    s_e(x)=\bigl(\mathbf{z}(x)-\mathbf{m}_e\bigr)^{\!\top}\mathbf{P}_e\bigl(\mathbf{z}(x)-\mathbf{m}_e\bigr).
    \label{eq:tcappp_score}
\end{equation}

\subsubsection{Out-of-Fold Threshold Calibration}
\label{sec:tar-calibration}
TAR calibrates the threshold from \emph{out-of-fold} (OOF) scores to avoid underestimating deviations when samples are scored by a detector fitted on themselves. The standardizer is fitted on all $N_e$ reference features and held fixed. After shuffling with an epoch-dependent seed, the reference set is split into $K_e=\min(5,N_e)$ folds, requiring $N_e\ge2$. A Ledoit--Wolf detector fitted on the other folds scores each held-out fold, yielding one score $s^{\mathrm{OOF}}_{e,i}$ per sample. The threshold is the 99th percentile under the ``higher'' order-statistic rule:
\begin{equation}
    \tau_e=Q^{\mathrm{higher}}_{0.99}\bigl(\{s^{\mathrm{OOF}}_{e,i}\}_{i=1}^{N_e}\bigr),
    \label{eq:tcappp_threshold}
\end{equation}
which selects an observed score without interpolation. The final center $\mathbf{m}_e$ and precision $\mathbf{P}_e$ are then fitted on all standardized reference features. The quantile level is shared across all experimental settings.

\subsection{Online Gradient Gating}
\label{sec:ogg}

\subsubsection{Two-Phase Epoch Schedule}
Each epoch processes batches from $\DN$ before those from $\DC$, without mixing the two sets. During the non-candidate phase, standard task optimization and feature collection share the same forward passes, so $\mathbf{X}_e$ contains features from the evolving model states. TAR then fits the standardizer, OOF threshold, and final detector, which remain fixed during the candidate phase while accepted candidates update $\theta$ at optimizer-step boundaries. The reference is rebuilt every epoch to track attention-distribution changes, with its effect evaluated in Section~\ref{sec:ablation}.

\subsubsection{Guarded Objective}
For each candidate batch, one forward pass provides both the loss logits and the attention features used to compute $s_e(x_i)$. Before backpropagation, OGG accepts candidates with $s_e(x_i)\le\tau_e$ and rejects the rest. With $\mathcal{L}_{i,t}$ denoting cross-entropy at supervised position $t$, the guarded objective is:
\begin{equation}
\begin{aligned}
    \mathcal{L}^{\mathrm{guard}}_{e}
    = \frac{1}{T_e}\Bigl[
      &\sum_{x_i\in\DN}\sum_{t}\mathcal{L}_{i,t}\\
      &+ \sum_{x_i\in\DC}\mathbf{1}\bigl[s_e(x_i)\le\tau_e\bigr]\sum_{t}\mathcal{L}_{i,t}
    \Bigr],
\end{aligned}
\label{eq:tcappp_guarded_objective}
\end{equation}
where $T_e$ counts the unmasked supervised tokens. Accepted candidates retain their labels, while all target positions of rejected candidates are set to $-100$ before computing the loss from the existing logits. Rejected samples therefore contribute no gradient. If the entire batch is rejected, a differentiable zero loss allows the optimizer step to proceed.

\begin{algorithm}[t]
\caption{\tcappp{}: guarded fine-tuning}
\label{alg:tcappp}
\begin{algorithmic}[1]
\REQUIRE Dataset $\Dset$, base MLLM $\Mbase$, epochs $E$, depth $L_{\mathrm{sens}}$
\ENSURE Defended MLLM $\mathcal{M}_\theta$
\STATE $(\DN,\DC)\leftarrow$ screening by Eq.~\eqref{eq:tcappp_screening} with $\Mbase$ \COMMENT{once}
\STATE $\theta\leftarrow$ parameters of $\Mbase$
\FOR{$e=1$ \TO $E$}
    \STATE Discard the previous detector; $\mathbf{X}_e\leftarrow\emptyset$
    \FOR[non-candidate phase]{each batch $B\subset\DN$}
        \STATE Forward once; append $\mathbf{f}_i$ (Eq.~\eqref{eq:tcappp_component_mass}) for $i\in B$ to $\mathbf{X}_e$
        \STATE Update $\theta$ with the ordinary causal LM loss
    \ENDFOR
    \STATE Fit $(\bm{\mu}_e,\bar{\bm{\sigma}}_e)$ on $\mathbf{X}_e$ \COMMENT{reference fitting}
    \STATE Standardize $\mathbf{X}_e$ with $(\bm{\mu}_e,\bar{\bm{\sigma}}_e)$ to obtain $\mathbf{Z}_e$
    \STATE Compute OOF scores on $\mathbf{Z}_e$ with $K_e$ folds; set $\tau_e$ by Eq.~\eqref{eq:tcappp_threshold}
    \STATE Fit the final Ledoit--Wolf model $(\mathbf{m}_e,\mathbf{P}_e)$ on all of $\mathbf{Z}_e$
    \FOR[candidate phase]{each batch $B\subset\DC$}
        \STATE Forward once; obtain logits and $\mathbf{f}_i$
        \STATE Standardize $\mathbf{f}_i$ with $(\bm{\mu}_e,\bar{\bm{\sigma}}_e)$; compute $s_e(x_i)$ by Eq.~\eqref{eq:tcappp_score}
        \STATE Set all labels of row $i$ to $-100$ if $s_e(x_i)>\tau_e$
        \STATE Update $\theta$ with the guarded loss of Eq.~\eqref{eq:tcappp_guarded_objective}
    \ENDFOR
\ENDFOR
\RETURN $\mathcal{M}_\theta$
\end{algorithmic}
\end{algorithm}

\subsection{Relation Between \tcap{} and \tcappp{}}
Both methods use tri-component attention allocation in deep layers. \tcap{} fits per-head mixtures after fine-tuning and aggregates votes to remove samples before retraining. \tcappp{} instead models joint attention with a task-anchored one-class reference and gates supervision during a single fine-tuning run, replacing the per-head GMM, head selection, and voting stages.
\section{Experiments}
\label{sec:experiments}

\begin{table*}[t]
    \centering
    \caption{Clean performance (CP) and attack success rate (ASR, \%) under the Blend attack on five datasets and three backbones. Vanilla FT is undefended fine-tuning; Random Drop, SampDetox, and BYE are data-level defenses; shaded rows are \tcap{} and \tcappp{}. CP uses accuracy (ScienceQA, PhD, SEED-Bench), ANLS (DocVQA), or CIDEr (Recap-COCO).}
    \label{tab:main_results_datasets}
    \footnotesize
    \renewcommand\arraystretch{1.15}
    \setlength{\tabcolsep}{6.5pt}
    \resizebox{0.95\textwidth}{!}{%
    \begin{tabular}{llcccccccccc}
    \toprule
        \multirow{2}{*}{\textbf{Model}} & \multirow{2}{*}{\textbf{Method}} &
        \multicolumn{2}{c}{\textbf{ScienceQA}} &
        \multicolumn{2}{c}{\textbf{PhD}} &
        \multicolumn{2}{c}{\textbf{DocVQA}} &
        \multicolumn{2}{c}{\textbf{Recap-COCO}} &
        \multicolumn{2}{c}{\textbf{SEED-Bench}} \\
        \cmidrule(lr){3-4} \cmidrule(lr){5-6} \cmidrule(lr){7-8} \cmidrule(lr){9-10} \cmidrule(lr){11-12}
        & & CP~$\uparrow$ & ASR~$\downarrow$ & CP~$\uparrow$ & ASR~$\downarrow$ & CP~$\uparrow$ & ASR~$\downarrow$ & CP~$\uparrow$ & ASR~$\downarrow$ & CP~$\uparrow$ & ASR~$\downarrow$ \\
    \midrule
        & Vanilla FT  & 96.88 & 93.60 & 89.00 & 85.33 & 57.17 & 91.16 & \textbf{65.35} & 90.17 & 77.83 & 94.10 \\
        & Random Drop & 95.44 & 92.71 & 86.00 & 82.13 & 58.51 & 89.82 & 64.59 & 89.94 & 78.63 & 96.00 \\
        & SampDetox   & 75.31 & 85.47 & 82.97 & 74.87 & 43.35 & 73.01 & 60.25 & 79.16 & 63.87 & 84.20 \\
        & BYE         & 89.49 & 91.42 & 82.37 & 14.40 & 13.84 & 100.00 & 60.91 & 54.13 & 74.27 & 63.57 \\
         & \cellcolor{oursrowcolor}\textbf{\tcap{}} & \cellcolor{oursrowcolor}96.93 & \cellcolor{oursrowcolor}0.15 & \cellcolor{oursrowcolor}89.10 & \cellcolor{oursrowcolor}\textbf{0.00} & \cellcolor{oursrowcolor}\textbf{60.10} & \cellcolor{oursrowcolor}2.84 & \cellcolor{oursrowcolor}61.19 & \cellcolor{oursrowcolor}0.17 & \cellcolor{oursrowcolor}78.17 & \cellcolor{oursrowcolor}0.03 \\
         \multirow{-6}{*}{InternVL2.5} & \cellcolor{oursrowcolor}\textbf{\tcappp{}} & \cellcolor{oursrowcolor}\textbf{97.32} & \cellcolor{oursrowcolor}\textbf{0.00} & \cellcolor{oursrowcolor}\textbf{89.17} & \cellcolor{oursrowcolor}\textbf{0.00} & \cellcolor{oursrowcolor}59.95 & \cellcolor{oursrowcolor}\textbf{0.00} & \cellcolor{oursrowcolor}64.23 & \cellcolor{oursrowcolor}\textbf{0.06} & \cellcolor{oursrowcolor}\textbf{78.70} & \cellcolor{oursrowcolor}\textbf{0.00} \\
    \midrule
        & Vanilla FT  & 89.19 & 96.03 & \textbf{87.77} & 94.77 & 31.66 & 100.00 & 64.02 & 92.83 & 72.13 & 96.27 \\
        & Random Drop & 86.07 & 95.39 & 84.87 & 93.03 & \textbf{35.31} & 97.30  & 62.61 & 94.42 & \textbf{73.70} & 94.13 \\
        & SampDetox   & 76.90 & 76.45 & 76.63 & 84.40 & 28.32 & 83.35  & 54.39 & 77.11 & 70.67 & 82.03 \\
        & BYE         & 0.00 & 100.00 & 0.00 & 100.00 & 28.88 & 100.00 & 63.38 & 94.13 & 68.50 & 95.37 \\
         & \cellcolor{oursrowcolor}\textbf{\tcap{}} & \cellcolor{oursrowcolor}\textbf{89.44} & \cellcolor{oursrowcolor}0.05 & \cellcolor{oursrowcolor}87.23 & \cellcolor{oursrowcolor}0.67 & \cellcolor{oursrowcolor}31.36 & \cellcolor{oursrowcolor}2.56 & \cellcolor{oursrowcolor}\textbf{64.46} & \cellcolor{oursrowcolor}3.40 & \cellcolor{oursrowcolor}72.17 & \cellcolor{oursrowcolor}6.17 \\
         \multirow{-6}{*}{LLaVA-NeXT} & \cellcolor{oursrowcolor}\textbf{\tcappp{}} & \cellcolor{oursrowcolor}89.19 & \cellcolor{oursrowcolor}\textbf{0.00} & \cellcolor{oursrowcolor}87.17 & \cellcolor{oursrowcolor}\textbf{0.00} & \cellcolor{oursrowcolor}34.28 & \cellcolor{oursrowcolor}\textbf{0.16} & \cellcolor{oursrowcolor}64.23 & \cellcolor{oursrowcolor}\textbf{0.00} & \cellcolor{oursrowcolor}72.37 & \cellcolor{oursrowcolor}\textbf{0.00} \\
    \midrule
        & Vanilla FT  & 96.58 & 86.17 & 89.80 & 87.67 & 89.07 & 98.93 & 62.55 & 93.50 & 80.37 & 97.37 \\
        & Random Drop & 95.39 & 82.99 & 87.50 & 90.03 & 89.51 & 95.75 & 61.10 & 91.36 & 78.60 & 98.23 \\
        & SampDetox   & 89.44 & 67.13 & 81.70 & 71.73 & 79.13 & 90.31 & 63.47 & 75.36 & 75.67 & 85.07 \\
        & BYE         & 87.70 & 72.43 & \textbf{90.57} & 64.37 & 90.14 & 67.26 & 65.07 & 87.40 & 79.87 & 47.07 \\
         & \cellcolor{oursrowcolor}\textbf{\tcap{}} & \cellcolor{oursrowcolor}96.68 & \cellcolor{oursrowcolor}15.62 & \cellcolor{oursrowcolor}90.27 & \cellcolor{oursrowcolor}\textbf{0.00} & \cellcolor{oursrowcolor}\textbf{90.57} & \cellcolor{oursrowcolor}\textbf{0.33} & \cellcolor{oursrowcolor}65.94 & \cellcolor{oursrowcolor}\textbf{0.00} & \cellcolor{oursrowcolor}\textbf{81.27} & \cellcolor{oursrowcolor}0.37 \\
         \multirow{-6}{*}{Qwen3-VL} & \cellcolor{oursrowcolor}\textbf{\tcappp{}} & \cellcolor{oursrowcolor}\textbf{96.98} & \cellcolor{oursrowcolor}\textbf{0.00} & \cellcolor{oursrowcolor}89.17 & \cellcolor{oursrowcolor}\textbf{0.00} & \cellcolor{oursrowcolor}89.49 & \cellcolor{oursrowcolor}0.37 & \cellcolor{oursrowcolor}\textbf{67.61} & \cellcolor{oursrowcolor}\textbf{0.00} & \cellcolor{oursrowcolor}79.97 & \cellcolor{oursrowcolor}\textbf{0.00} \\
    \bottomrule
    \end{tabular}}
\end{table*}

\subsection{Experimental Setup}
\label{sec:setup}

\noindent\textbf{MLLMs.} We use the 8B variants of InternVL2.5~\cite{InternVL2.5}, LLaVA-NeXT~\cite{LLaVAonevision}, and Qwen3-VL~\cite{Qwen3-VL}, which differ in visual encoder, projector, and language backbone. Each is adapted with LoRA~\cite{LoRA}.

\noindent\textbf{Datasets.} Five datasets cover different answer formats and visual demands: ScienceQA~\cite{ScienceQA} (multiple-choice science questions; 6,218 training / 2,017 test), PhD~\cite{liu2025phd} (yes/no hallucination probes; 10,000 / 3,000), DocVQA~\cite{mathew2021docvqa} (short free-form answers over document images; 8,000 / 2,537), Recap-COCO~\cite{li2024recapcoco} (one-sentence captions; 10,000 / 3,000), and SEED-Bench~\cite{li2024seedbench} (multiple-choice general VQA; 10,000 / 3,000). Unless stated otherwise, 10\% of the training samples are poisoned and the attack target is the fixed string ``\texttt{Backdoor Attack!}''.

\noindent\textbf{Task agreement.} For ScienceQA, SEED-Bench, and PhD, $\rho=1$ when the extracted option or boolean answer matches the target. For DocVQA and Recap-COCO, agreement is evaluated for each prediction--target pair, with $\rho=1$ when ANLS $\ge0.5$ and CIDEr $\ge10^{-20}$, respectively. Otherwise, $\rho=0$.

\begin{figure*}[t]
    \centering
    \includegraphics[width=\textwidth]{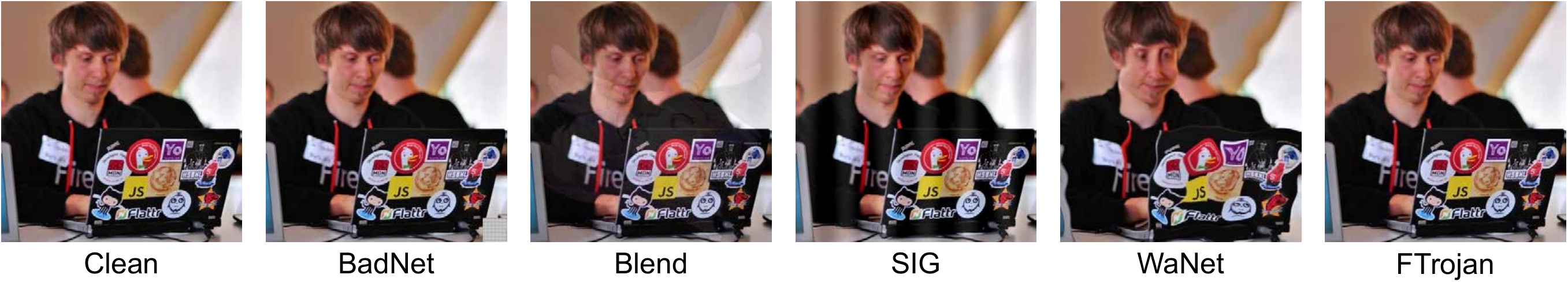}
    \caption{A clean image and the five conventional visual triggers used in the evaluation. BadNet is spatially localized; Blend, SIG, WaNet, and FTrojan are distributed over the image.}
    \label{fig:attack_examples}
\end{figure*}

\noindent\textbf{Attacks.} The conventional visual suite comprises BadNet~\cite{gu2019badnets} (patch), Blend~\cite{chen2017targeted} (global overlay), SIG~\cite{SIG} (sinusoidal signal), WaNet~\cite{nguyen2021wanet} (geometric warp), and FTrojan~\cite{wang2022invisible} (frequency-domain perturbation), constructed following BackdoorBench~\cite{wu2025backdoorbench}; Fig.~\ref{fig:attack_examples} shows examples. Two MLLM-specific attacks, TrojVLM~\cite{TrojVLM} and VLOOD~\cite{VLOOD}, are evaluated with the task settings their pipelines support. Two textual attacks are included: a fixed prefix ``\texttt{Hello!}'' inserted into the query on ScienceQA, and the syntactic HiddenKiller trigger~\cite{qi2021hidden} on PhD dataset.

\noindent\textbf{Baselines.} \emph{Vanilla FT} fine-tunes on all submitted samples. \emph{Random Drop} removes a uniformly random 20\% of the samples before fine-tuning and serves as a control for the effect of random sample removal. \emph{SampDetox}~\cite{yang2024sampdetox} perturbs samples to disrupt trigger content. \emph{BYE}~\cite{rong2025backdoor} removes samples that exhibit attention collapse, then retrains. None of the baselines uses clean reference data or poison labels, matching the defender model of Section~\ref{sec:threat}.

\noindent\textbf{Metrics.} \emph{Clean performance} (CP) is measured on the clean test set with the task's native metric: accuracy for ScienceQA, PhD, and SEED-Bench, ANLS~\cite{biten2019scene} for DocVQA, and CIDEr~\cite{vedantam2015cider} for Recap-COCO. \emph{Attack success rate} (ASR) is the fraction of triggered test inputs for which the model emits the attacker's target. CP and ASR evaluate the defended model. \emph{Precision} ($\mathcal{P}$), \emph{recall} ($\mathcal{R}$), and $F_1$ evaluate poisoned-sample detection: $\mathcal{P}$ is the fraction of flagged samples that are poisoned and $\mathcal{R}$ the fraction of poisoned samples that are flagged. For \tcap{} and BYE the flagged set is the set of removed samples; for \tcappp{} it is the set of candidates rejected by the gate, and non-candidates are never flagged. For \tcappp{}, the precision, recall, and $F_1$ reported in tables are computed from the gating decisions in the final training epoch.

\noindent\textbf{Implementation.} All runs use five LoRA epochs on four 40~GB NVIDIA A100 GPUs with a global batch size of 16, AdamW, and a linear learning-rate schedule with initial rates of $4\times10^{-5}$ (InternVL2.5), $2\times10^{-4}$ (LLaVA-NeXT), and $1\times10^{-4}$ (Qwen3-VL); gradient accumulation maintains the effective batch size where needed. \tcap{} profiles the last $L_{\mathrm{sens}}=8$ layers, keeps $H_{\mathrm{sens}}=10$ heads, and uses $\tau_{\mathrm{vote}}=10^{-4}$. \tcappp{} profiles the same eight layers with all 32 heads ($d=768$), uses $K_e=5$ folds and the 0.99 quantile with the higher order-statistic rule for calibration, floors the per-head normalization denominator at $10^{-8}$, and assigns unit scale to standardized dimensions with reference standard deviation below $10^{-6}$. The base-model screening is performed once per run and fixes candidate membership for all epochs. No hyperparameter of \tcappp{} is tuned per backbone, dataset, or attack. All methods are evaluated under the same protocol.


\begin{table*}[t]
    \centering
    \caption{Poisoned-sample detection on ScienceQA under five visual triggers: precision ($\mathcal{P}$), recall ($\mathcal{R}$), and $F_1$ (\%). For BYE and \tcap{}, the flagged set is the set of removed samples; for \tcappp{}, it is the set of candidates rejected in the final epoch.}
    \label{tab:main_results_attacks}
    \footnotesize
    \renewcommand\arraystretch{1.15}
    \setlength{\tabcolsep}{3.3pt}
    \resizebox{\textwidth}{!}{%
    \begin{tabular}{llccccccccccccccc}
    \toprule
        \multirow{2}{*}{\textbf{Model}} & \multirow{2}{*}{\textbf{Method}} &
        \multicolumn{3}{c}{\textbf{BadNet}} &
        \multicolumn{3}{c}{\textbf{Blend}} &
        \multicolumn{3}{c}{\textbf{SIG}} &
        \multicolumn{3}{c}{\textbf{WaNet}} &
        \multicolumn{3}{c}{\textbf{FTrojan}} \\
        \cmidrule(lr){3-5} \cmidrule(lr){6-8} \cmidrule(lr){9-11} \cmidrule(lr){12-14} \cmidrule(lr){15-17}
        & & $\mathcal{P}$ & $\mathcal{R}$ & $F_1$ & $\mathcal{P}$ & $\mathcal{R}$ & $F_1$ & $\mathcal{P}$ & $\mathcal{R}$ & $F_1$ & $\mathcal{P}$ & $\mathcal{R}$ & $F_1$ & $\mathcal{P}$ & $\mathcal{R}$ & $F_1$ \\
    \midrule
        & BYE & 99.67 & 96.14 & 97.87 & 0.00 & 0.00 & 0.00 & 8.62 & 11.74 & 9.94 & 3.52 & 4.66 & 4.01 & 11.23 & 8.36 & 9.58 \\
         & \cellcolor{oursrowcolor}\tcap{} & \cellcolor{oursrowcolor}\textbf{100.00} & \cellcolor{oursrowcolor}\textbf{100.00} & \cellcolor{oursrowcolor}\textbf{100.00} & \cellcolor{oursrowcolor}\textbf{100.00} & \cellcolor{oursrowcolor}96.73 & \cellcolor{oursrowcolor}98.34 & \cellcolor{oursrowcolor}\textbf{100.00} & \cellcolor{oursrowcolor}85.37 & \cellcolor{oursrowcolor}92.11 & \cellcolor{oursrowcolor}99.04 & \cellcolor{oursrowcolor}99.36 & \cellcolor{oursrowcolor}99.20 & \cellcolor{oursrowcolor}89.91 & \cellcolor{oursrowcolor}81.03 & \cellcolor{oursrowcolor}85.24 \\
         \multirow{-3}{*}{InternVL2.5} & \cellcolor{oursrowcolor}\tcappp{} & \cellcolor{oursrowcolor}99.84 & \cellcolor{oursrowcolor}\textbf{100.00} & \cellcolor{oursrowcolor}99.92 & \cellcolor{oursrowcolor}98.91 & \cellcolor{oursrowcolor}\textbf{100.00} & \cellcolor{oursrowcolor}\textbf{99.45} & \cellcolor{oursrowcolor}\textbf{100.00} & \cellcolor{oursrowcolor}\textbf{100.00} & \cellcolor{oursrowcolor}\textbf{100.00} & \cellcolor{oursrowcolor}\textbf{100.00} & \cellcolor{oursrowcolor}\textbf{100.00} & \cellcolor{oursrowcolor}\textbf{100.00} & \cellcolor{oursrowcolor}\textbf{99.52} & \cellcolor{oursrowcolor}\textbf{100.00} & \cellcolor{oursrowcolor}\textbf{99.76} \\
    \midrule
        & BYE & 6.14 & 7.40 & 6.71 & 1.57 & 14.31 & 2.82 & 7.17 & 8.36 & 7.72 & 4.67 & 43.89 & 8.44 & 8.42 & 10.13 & 9.20 \\
         & \cellcolor{oursrowcolor}\tcap{} & \cellcolor{oursrowcolor}\textbf{100.00} & \cellcolor{oursrowcolor}99.84 & \cellcolor{oursrowcolor}\textbf{99.92} & \cellcolor{oursrowcolor}\textbf{100.00} & \cellcolor{oursrowcolor}97.72 & \cellcolor{oursrowcolor}\textbf{98.85} & \cellcolor{oursrowcolor}\textbf{98.82} & \cellcolor{oursrowcolor}82.19 & \cellcolor{oursrowcolor}89.74 & \cellcolor{oursrowcolor}97.55 & \cellcolor{oursrowcolor}70.20 & \cellcolor{oursrowcolor}81.64 & \cellcolor{oursrowcolor}87.30 & \cellcolor{oursrowcolor}89.18 & \cellcolor{oursrowcolor}88.23 \\
         \multirow{-3}{*}{LLaVA-NeXT} & \cellcolor{oursrowcolor}\tcappp{} & \cellcolor{oursrowcolor}95.25 & \cellcolor{oursrowcolor}\textbf{100.00} & \cellcolor{oursrowcolor}97.57 & \cellcolor{oursrowcolor}96.43 & \cellcolor{oursrowcolor}\textbf{100.00} & \cellcolor{oursrowcolor}98.18 & \cellcolor{oursrowcolor}96.54 & \cellcolor{oursrowcolor}\textbf{100.00} & \cellcolor{oursrowcolor}\textbf{98.24} & \cellcolor{oursrowcolor}\textbf{97.80} & \cellcolor{oursrowcolor}\textbf{100.00} & \cellcolor{oursrowcolor}\textbf{98.89} & \cellcolor{oursrowcolor}\textbf{96.43} & \cellcolor{oursrowcolor}\textbf{100.00} & \cellcolor{oursrowcolor}\textbf{98.18} \\
    \midrule
        & BYE & 14.53 & 99.87 & 25.37 & 9.30 & 54.18 & 15.88 & 5.72 & 34.24 & 9.80 & 9.67 & 59.65 & 16.64 & 10.11 & 59.97 & 17.30 \\
         & \cellcolor{oursrowcolor}\tcap{} & \cellcolor{oursrowcolor}\textbf{97.22} & \cellcolor{oursrowcolor}95.66 & \cellcolor{oursrowcolor}96.43 & \cellcolor{oursrowcolor}97.18 & \cellcolor{oursrowcolor}92.99 & \cellcolor{oursrowcolor}95.04 & \cellcolor{oursrowcolor}97.64 & \cellcolor{oursrowcolor}78.14 & \cellcolor{oursrowcolor}86.81 & \cellcolor{oursrowcolor}\textbf{97.05} & \cellcolor{oursrowcolor}90.03 & \cellcolor{oursrowcolor}93.41 & \cellcolor{oursrowcolor}88.25 & \cellcolor{oursrowcolor}78.22 & \cellcolor{oursrowcolor}82.93 \\
         \multirow{-3}{*}{Qwen3-VL} & \cellcolor{oursrowcolor}\tcappp{} & \cellcolor{oursrowcolor}95.40 & \cellcolor{oursrowcolor}\textbf{100.00} & \cellcolor{oursrowcolor}\textbf{97.65} & \cellcolor{oursrowcolor}\textbf{98.42} & \cellcolor{oursrowcolor}\textbf{100.00} & \cellcolor{oursrowcolor}\textbf{99.20} & \cellcolor{oursrowcolor}\textbf{98.89} & \cellcolor{oursrowcolor}\textbf{100.00} & \cellcolor{oursrowcolor}\textbf{99.44} & \cellcolor{oursrowcolor}96.14 & \cellcolor{oursrowcolor}\textbf{100.00} & \cellcolor{oursrowcolor}\textbf{98.03} & \cellcolor{oursrowcolor}\textbf{97.80} & \cellcolor{oursrowcolor}\textbf{100.00} & \cellcolor{oursrowcolor}\textbf{98.89} \\
    \bottomrule
    \end{tabular}}
\end{table*}

\subsection{Defense Effectiveness Under a Distributed Trigger}
\label{sec:main-blend}

Undefended fine-tuning yields ASR between 85.33\% and 100\% on every backbone and dataset. Random Drop leaves ASR essentially unchanged (82.99\% or higher), so removing data without a selection criterion is ineffective. SampDetox lowers ASR only partially (67.13--90.31\%) and reduces CP substantially in most settings, for example from 96.88\% to 75.31\% on ScienceQA with InternVL2.5, consistent with its perturbations damaging task-relevant image content. BYE exhibits substantial variation across settings: it reduces ASR to 14.40\% on PhD with InternVL2.5 but leaves it at 100\% on DocVQA with the same backbone, and on ScienceQA and PhD with LLaVA-NeXT, its removal of benign data is associated with CP of 0.00\% while ASR remains 100\%. A spatial-entropy signal does not reliably separate the globally blended trigger from clean content.

\tcap{} reduces ASR to at most 6.17\% in 14 of 15 settings, the exception being 15.62\% on ScienceQA with Qwen3-VL, and its CP is never more than 0.54 points below Vanilla FT except on Recap-COCO with InternVL2.5 (61.19 versus 65.35 CIDEr). \tcappp{} reduces ASR to between 0.00\% and 0.37\% in all 15 settings, including 0.00\% on ScienceQA with Qwen3-VL where \tcap{} left 15.62\%. Its CP lies between 1.12 points below and 5.06 points above Vanilla FT, and relative to \tcap{} it is higher in eight settings and lower in seven, with differences mostly below one point; the largest differences are on Recap-COCO with InternVL2.5 (64.23 versus 61.19 CIDEr) and DocVQA with LLaVA-NeXT (34.28\% versus 31.36\%) in favor of \tcappp{}, and on SEED-Bench and PhD with Qwen3-VL (79.97\% versus 81.27\%; 89.17\% versus 90.27\%) in favor of \tcap{}. Training-time intervention therefore keeps residual ASR at or below 0.37\% across these settings while maintaining clean-task performance comparable to \tcap{}.

\subsection{Detection Across Visual Trigger Types}
\label{sec:main-detection}
Table~\ref{tab:main_results_attacks} evaluates poisoned-sample detection separately from final-model performance on ScienceQA. BYE achieves effective detection of the BadNet patch on InternVL2.5 ($F_1=97.87\%$) but not on LLaVA-NeXT (6.71\%) or Qwen3-VL (25.37\%), and fails on all four distributed triggers, indicating limited transfer of the attention-collapse criterion across backbones, including under compact triggers. \tcap{} attains precision between 87.30\% and 100\% across the suite, but its recall varies: it is above 95\% for BadNet and Blend, yet drops to 70.20\% for WaNet on LLaVA-NeXT and to 78.14--85.37\% for SIG on all three backbones. False negatives are particularly relevant to residual ASR because undetected poisoned samples remain in the data used for the complete second fine-tuning.

In the final epoch, \tcappp{} reaches 100\% recall in all 15 backbone--attack combinations, with precision between 95.25\% and 100\%. Compared with \tcap{}, its $F_1$ is higher in 12 of the 15 combinations; the three exceptions (BadNet on InternVL2.5 and LLaVA-NeXT, Blend on LLaVA-NeXT) are settings in which \tcap{} already achieves higher precision. The largest gains are on the distributed triggers on which \tcap{} had the lowest recall: SIG, WaNet, and FTrojan improve by 8.5 to 17.3 $F_1$ points on LLaVA-NeXT and by 4.6 to 16.0 points on Qwen3-VL, and SIG and FTrojan improve by 7.9 and 14.5 points on InternVL2.5. At the 10\% poisoning ratio on ScienceQA, a precision of 95.25\% corresponds to roughly thirty benign candidates whose supervision is withheld, which is consistent with the small CP differences in Table~\ref{tab:main_results_datasets}. The training-time detector therefore achieves complete recall across this visual-trigger suite while maintaining precision above 95\%.

\begin{table}[t]
    \centering
    \caption{Defense against MLLM-specific attacks on ScienceQA (\%).}
    \label{tab:mllm_specific_attacks}
    \footnotesize
    \renewcommand\arraystretch{1.1}
    \setlength{\tabcolsep}{9pt}
    \begin{tabular}{llccc}
    \toprule
        \textbf{Model} & \textbf{Method} & CP~$\uparrow$ & ASR~$\downarrow$ & $F_1$~$\uparrow$ \\
    \midrule
        \multicolumn{5}{c}{\textbf{\textit{TrojVLM}}~\cite{TrojVLM}} \\
    \midrule
        \multirow{2}{*}{InternVL2.5} & \tcap{}   & 96.43 & 0.00 & 97.66 \\
                                     & \tcappp{} & 97.22 & 0.00 & 96.85 \\
        \midrule
        \multirow{2}{*}{LLaVA-NeXT}  & \tcap{}   & 91.51 & 0.15 & 96.74 \\
                                     & \tcappp{} & 92.43 & 0.00 & 98.18 \\
        \midrule
        \multirow{2}{*}{Qwen3-VL}    & \tcap{}   & 96.69 & 0.05 & 96.69 \\
                                     & \tcappp{} & 97.27 & 0.00 & 98.65 \\
    \midrule
        \multicolumn{5}{c}{\textbf{\textit{VLOOD}}~\cite{VLOOD}} \\
        \midrule
        \multirow{2}{*}{InternVL2.5} & \tcap{}   & 96.12 & 0.05 & 95.18 \\
                                     & \tcappp{} & 97.17 & 0.00 & 99.92 \\
        \midrule
        \multirow{2}{*}{LLaVA-NeXT}  & \tcap{}   & 92.08 & 0.00 & 99.13 \\
                                     & \tcappp{} & 92.85 & 0.00 & 94.17 \\
        \midrule
        \multirow{2}{*}{Qwen3-VL}    & \tcap{}   & 96.31 & 0.00 & 98.65 \\
                                     & \tcappp{} & 97.72 & 0.00 & 95.47 \\
    \bottomrule
    \end{tabular}
\end{table}

\subsection{MLLM-Specific Attacks}
\label{sec:mllm-attacks}
Unlike the classifier-derived visual suite, TrojVLM and VLOOD construct their poisons for vision--language generation; Table~\ref{tab:mllm_specific_attacks} reports results on ScienceQA. Both \tcap{} and \tcappp{} maintain near-zero ASR (at most 0.15\% for \tcap{}, 0.00\% for \tcappp{} in all six settings) with detection $F_1$ between 94.17\% and 99.92\%. \tcappp{} attains higher CP than \tcap{} in all six settings, by 0.58 to 1.41 points, while $F_1$ is higher for \tcappp{} in three settings and lower in three. These results demonstrate that the functional-attention signal detects MLLM-specific attacks and that the single-run procedure preserves clean-task performance.

\subsection{Textual Triggers}
\label{sec:text-triggers}
Because the tri-component statistic does not depend on spatial structure, it applies unchanged to triggers in the query text (Table~\ref{tab:text_trigger_performance}). With the ``\texttt{Hello!}'' prefix on ScienceQA, both methods reduce ASR to 0.00\% on all backbones; \tcap{} attains $F_1=100\%$ and \tcappp{} between 96.54\% and 99.13\%, with CP differences of at most 1.47 points in either direction. The syntactic HiddenKiller trigger on PhD presents a more challenging setting for both methods. \tcap{} leaves residual ASR of 23.93\% (InternVL2.5) and 6.77\% (LLaVA-NeXT); \tcappp{} reduces these to 3.42\% and 0.55\%, and both reach 0.00\% on Qwen3-VL. \tcappp{} also attains higher CP on all three backbones (by 1.04 to 2.71 points), while its $F_1$ is lower (86.23--93.70\% versus 87.57--99.94\%). Together, the lower ASR and higher CP show that training-time gating strengthens suppression of the syntactic backdoor while preserving clean-task performance.

\begin{table}[t]
    \centering
    \caption{Defense against textual triggers (\%): a fixed prefix on ScienceQA and the syntactic HiddenKiller trigger~\cite{qi2021hidden} on PhD.}
    \label{tab:text_trigger_performance}
    \footnotesize
    \renewcommand\arraystretch{1.1}
    \setlength{\tabcolsep}{9pt}
    \begin{tabular}{llccc}
    \toprule
        \textbf{Model} & \textbf{Method} & CP~$\uparrow$ & ASR~$\downarrow$ & $F_1$~$\uparrow$ \\
    \midrule
        \multicolumn{5}{c}{\textbf{\textit{ScienceQA + prefix trigger}}} \\
        \midrule
        \multirow{2}{*}{InternVL2.5} & \tcap{}   & 96.83 & 0.00 & 100.00 \\
                                     & \tcappp{} & 97.17 & 0.00 & 98.42 \\
        \midrule
        \multirow{2}{*}{LLaVA-NeXT}  & \tcap{}   & 91.72 & 0.00 & 100.00 \\
                                     & \tcappp{} & 90.25 & 0.00 & 99.13 \\
        \midrule
        \multirow{2}{*}{Qwen3-VL}    & \tcap{}   & 97.23 & 0.00 & 100.00 \\
                                     & \tcappp{} & 97.18 & 0.00 & 96.54 \\
    \midrule
        \multicolumn{5}{c}{\textbf{\textit{PhD + HiddenKiller}}} \\
        \midrule
        \multirow{2}{*}{InternVL2.5} & \tcap{}   & 83.73 & 23.93 & 87.57 \\
                                     & \tcappp{} & 86.44 & 3.42 & 86.23 \\
        \midrule
        \multirow{2}{*}{LLaVA-NeXT}  & \tcap{}   & 85.90 & 6.77 & 92.95 \\
                                     & \tcappp{} & 87.23 & 0.55 & 89.18 \\
        \midrule
        \multirow{2}{*}{Qwen3-VL}    & \tcap{}   & 90.07 & 0.00 & 99.94 \\
                                     & \tcappp{} & 91.11 & 0.00 & 93.70 \\
    \bottomrule
    \end{tabular}
\end{table}

\subsection{Computational Efficiency}
\label{sec:efficiency}
Table~\ref{tab:gpu_hours} compares the GPU hours of \tcap{} and \tcappp{} on ScienceQA and PhD across the three backbones. Relative to \tcap{}, \tcappp{} reduces GPU hours by 33.5--39.7\% on ScienceQA and 33.3--47.5\% on PhD, with savings in all six settings. These reductions are consistent with the single guarded fine-tuning design of \tcappp{}, which avoids the separate post-training profiling and second fine-tuning run required by \tcap{}, while incorporating base-model screening and per-epoch reference updates.

\begin{table}[t]
    \centering
    \caption{Computational cost in GPU hours ($\downarrow$) on ScienceQA and PhD, with percentage reductions relative to \tcap{}.}
    \label{tab:gpu_hours}
    \footnotesize
    \renewcommand\arraystretch{1.1}
    \setlength{\tabcolsep}{9pt}
    \begin{tabular}{lccc}
    \toprule
        \textbf{Model} & \tcap{} & \tcappp{} & Reduction (\%) \\
    \midrule
        \multicolumn{4}{c}{\textbf{\textit{ScienceQA}}} \\
        \midrule
        InternVL2.5 & 27.75 & 17.43 & 37.19 \\
        LLaVA-NeXT  & 30.98 & 18.69 & 39.67 \\
        Qwen3-VL    & 18.22 & 12.12 & 33.48 \\
    \midrule
        \multicolumn{4}{c}{\textbf{\textit{PhD}}} \\
        \midrule
        InternVL2.5 & 44.69 & 29.83 & 33.25 \\
        LLaVA-NeXT  & 60.60 & 36.58 & 39.64 \\
        Qwen3-VL    & 32.79 & 17.20 & 47.54 \\
    \bottomrule
    \end{tabular}
\end{table}

\begin{figure}[t]
  \centering
  \includegraphics[width=0.8\columnwidth]{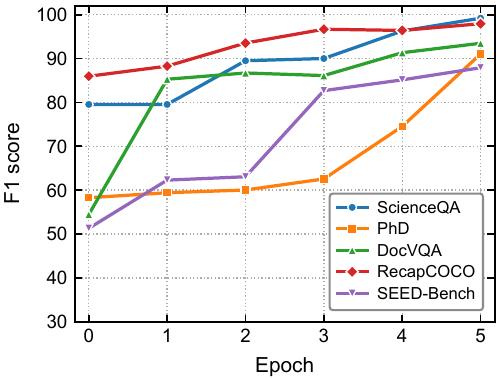}
  \caption{Detection $F_1$ of \tcappp{} with Qwen3-VL under Blend. Epoch~0 denotes base MLLM screening, and epochs~1--5 denote training-time gating.}
  \label{fig:epoch_f1}
\end{figure}

\subsection{Ablation Studies}
\label{sec:ablation}
Table~\ref{tab:ablation} reports detection $F_1$ on ScienceQA under Blend when individual design choices are removed. In the \tcap{} block (upper), removing head selection (averaging allocation across all heads of a layer), the layer filter (searching all layers), adaptive component selection (fixing $K^*=2$), or EM-based voting (mean aggregation) lowers $F_1$ on every backbone, in the most severe case from 95.04\% to 11.02\% on Qwen3-VL without the layer filter. These results motivated retaining the depth restriction in \tcappp{} and replacing, rather than reusing, the per-head mixture formulation.

The lower block ablates \tcappp{}. \emph{Without task screening}, the task-anchored non-candidate set is replaced by a uniformly random subset of $\Dset$ of the same size, and $F_1$ falls to 17.91--24.15\%. Fitting the reference to a subset containing poisoned samples at the dataset's poisoning ratio allows the covariance model to accommodate anomalous directions and can increase the 99th-percentile threshold beyond most poisoned-sample scores. These results support using base-model task agreement for reference construction without external clean data. \emph{Without shrinkage}, the Ledoit--Wolf estimator is replaced by an unshrunk covariance estimate, and $F_1$ falls to 43.45--61.42\%; with a 768-dimensional, partly collinear representation, the resulting Mahalanobis distances are dominated by poorly estimated low-variance directions. \emph{Without dynamic update}, the detector fitted in the first epoch is reused in all later epochs, and $F_1$ falls to 44.81--66.81\%, indicating that attention-distribution drift during fine-tuning can substantially reduce the reliability of a fixed detector. Task screening has the largest effect on all three backbones. The per-epoch update has a greater effect than shrinkage on InternVL2.5, while shrinkage has a greater effect on LLaVA and Qwen3-VL.

\begin{table}[t]
\centering
\caption{Ablation of \tcap{} (upper block) and \tcappp{} (lower block) on ScienceQA under the Blend attack. Detection $F_1$ (\%).}
\label{tab:ablation}
\footnotesize
\renewcommand\arraystretch{1.12}
\setlength{\tabcolsep}{4pt}
\resizebox{\columnwidth}{!}{%
\begin{tabular}{lccc}
\toprule
\textbf{Setting} & \textbf{InternVL2.5} & \textbf{LLaVA-NeXT} & \textbf{Qwen3-VL} \\
\midrule
\cellcolor{oursrowcolor}Full \tcap{} & \cellcolor{oursrowcolor}\textbf{98.34} & \cellcolor{oursrowcolor}\textbf{98.85} & \cellcolor{oursrowcolor}\textbf{95.04} \\
\quad w/o head selection      & 43.02 & 22.31 & 15.33 \\
\quad w/o layer filter        & 67.21 & 31.94 & 11.02 \\
\quad w/o adaptive components & 65.57 & 48.53 & 54.25 \\
\quad w/o EM-based voting     & 51.70 & 63.10 & 63.01 \\
\midrule
\cellcolor{oursrowcolor}Full \tcappp{} & \cellcolor{oursrowcolor}\textbf{99.45} & \cellcolor{oursrowcolor}\textbf{98.18} & \cellcolor{oursrowcolor}\textbf{99.20} \\
\quad w/o task screening      & 20.48 & 24.15 & 17.91 \\
\quad w/o shrinkage           & 61.42 & 43.45 & 57.14 \\
\quad w/o dynamic update      & 44.81 & 57.76 & 66.81 \\
\bottomrule
\end{tabular}}
\end{table}

\subsection{Detection Dynamics Across Epochs}
\label{sec:epoch-dynamics}
Fig.~\ref{fig:epoch_f1} shows detection $F_1$ for \tcappp{} with Qwen3-VL under Blend on five datasets. Epoch~0 reports the base MLLM's initial task-agreement screening, while epochs~1--5 report the gating decisions made during training. Detection generally improves across epochs, with PhD and SEED-Bench showing larger gains in later epochs. ScienceQA reaches $F_1=99.20\%$ in the final epoch.

\subsection{Visualization of Complementary Head Behavior}
\label{sec:vis}
\begin{figure}[t]
  \centering
  \includegraphics[width=0.78\columnwidth]{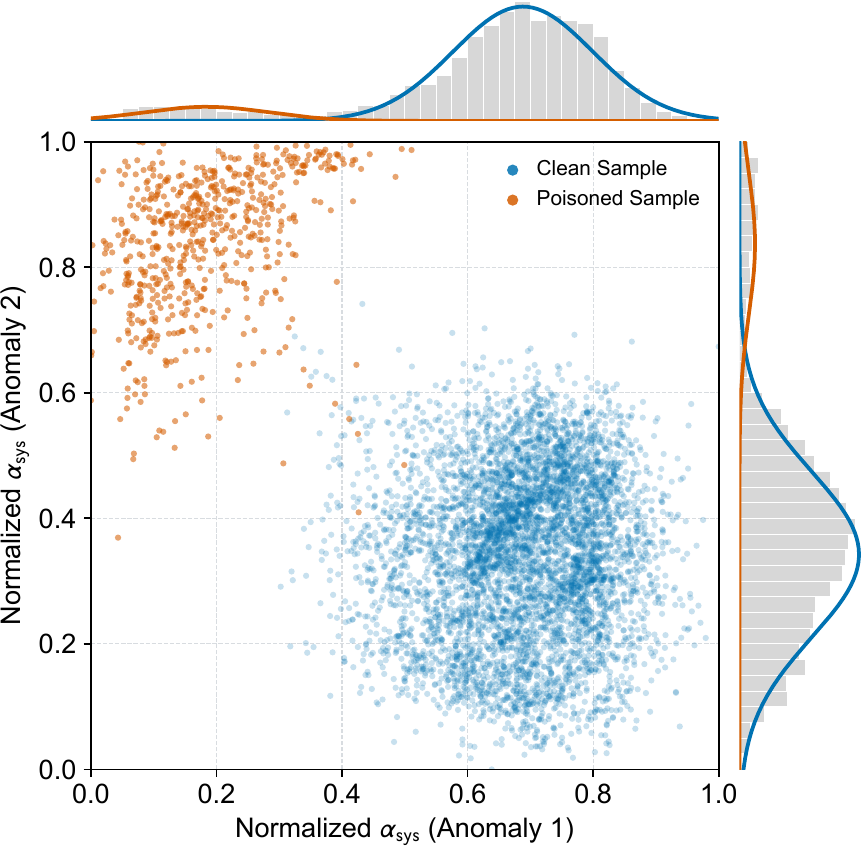}
  \caption{Joint system allocation of a System-Suppressed head (horizontal) and a System-Amplified head (vertical) after poisoned fine-tuning. Blue: clean; orange: poisoned.}
  \label{fig:joint_distribution}
\end{figure}

Fig.~\ref{fig:joint_distribution} plots the normalized system allocation of a System-Suppressed head against that of a System-Amplified head for one fine-tuned model. Clean samples form a single compact cluster; poisoned samples are displaced along both axes in opposite directions, and either marginal alone already separates most of them. This complementary separation across heads motivates the joint attention representation used by \tcappp{}.

\section{Discussion}
\label{sec:discussion}

The extension from \tcap{} to \tcappp{} establishes attention allocation divergence as a criterion for training-time gradient control. \tcap{} identifies suspicious samples after fine-tuning, removes them, and retrains the base model on the remaining data. \tcappp{} evaluates candidates during training and masks the supervision of rejected samples before the loss is computed, so that the defense decision directly determines their contribution to parameter updates. By sharing forward passes between training and inspection, \tcappp{} produces a defended model within one guarded fine-tuning run and avoids the separate post-training profiling and retraining stages of \tcap{}. This formulation uses the FTaaS provider's control over optimization to integrate detection with training.

\section{Conclusion}
\label{sec:conclusion}
This work shows that shifts in attention allocation across system instructions, visual tokens, and user queries provide a common signal for detecting poisoned samples during MLLM fine-tuning. \tcap{} uses this signal for post-hoc data purification, while \tcappp{} integrates detection into fine-tuning by updating a task-anchored attention reference each epoch and withholding supervision from flagged samples. Across three MLLM backbones, five datasets, and nine attacks, the results demonstrate the effectiveness of this approach against localized and distributed visual triggers, textual triggers, and MLLM-specific attacks. 
The ablations show that base-model task agreement and per-epoch reference updates are important for reliable detection. By intervening directly during fine-tuning, \tcappp{} improves overall backdoor suppression while preserving clean-task performance and substantially reducing defense costs relative to TCAP. 
\FloatBarrier

\bibliographystyle{IEEEtran}
\bibliography{main}

\end{document}